\documentclass[10pt,twocolumn,letterpaper]{article}

\usepackage{cvpr}              

\definecolor{orange}{rgb}{1,0.5,0}
\definecolor{gr}{rgb}{0,0.65,0}
\definecolor{mygray}{gray}{0.95}

\newcommand{\x}{\mathbf{x}}

\usepackage{xspace}
\newcommand{\method}{ASL-OOD\xspace}

\definecolor{cvprblue}{rgb}{0.21,0.49,0.74}
\usepackage[pagebackref,breaklinks,colorlinks,allcolors=cvprblue]{hyperref}

\usepackage{colortbl}
\usepackage{booktabs}
\usepackage{makecell}
\usepackage{multirow}
\usepackage{pifont}
\usepackage[most]{tcolorbox}

\newcommand{\topline}{\Xhline{0.8pt}}
\newcommand{\bottomline}{\Xhline{0.8pt}}

\def\confName{CVPR}
\def\confYear{2027}

\title{Activation Space Learning for Out-of-Distribution Detection}

\author{
Lars Doorenbos \qquad Juergen Gall\\
University of Bonn \& Lamarr Institute for Machine Learning and Artificial Intelligence\\
{\tt\small \{doorenbos,gall\}@iai.uni-bonn.de}
}

\begin{document}
\maketitle

\begin{abstract}

Recognizing out-of-distribution (OOD) samples is critical for the real-world deployment of machine learning systems, yet current methods for OOD detection largely rely on hand-crafted heuristics that separate seen from unseen classes. 
In this paper, we take a different approach. 
Similar to weight space learning, which studies the common structure of neural networks by analyzing and leveraging their parameters, we hypothesize that neural networks also exhibit common structures in their full activation traces on both normal and OOD samples.
To exploit this, we propose a new learning paradigm called activation space learning (ASL), which uses full activation traces of open-source neural networks as a data modality with the goal of modeling and understanding their structure.
Building on this, we create \method, a transformer model that operates on tokenized activations across layers to distinguish normal from abnormal behavior.
In turn, this allows us to perform OOD detection for unseen models without access to their training data, which we evaluate against strong baselines across unseen random seeds, training datasets, architectures, and tasks, showing the strong performance and generalization of \method.
We will release our code. 

\end{abstract}    
\section{Introduction}
\label{sec:intro}

Deep learning models are increasingly used in mission-critical systems due to their impressive capabilities. 
Neural network classifiers, for instance, can quickly and accurately process and label incoming samples that are related to the \textit{in-distribution} (ID) data the model was trained on, for which the models behave as expected. 
However, their ability to extrapolate beyond their training data remains limited and leads to unexpected behavior on \textit{out-of-distribution} (OOD) samples, where predictions are often silently incorrect. 
Ultimately, these silent failures undermine the reliability of machine learning systems in mission-critical applications and can have fatal consequences.

As a result, there has been significant research into methods for OOD detection, whose goal is to detect samples at inference time that do not belong to the training distribution and should not be processed by the subsequent model. 
Particularly relevant are methods that can be applied to any model, i.e., methods that do not assume access to training data or labels, due to their generality and applicability to a large range of scenarios. 
Especially in the current landscape, where pre-trained models with unavailable or unknown training datasets are increasingly being used, these methods capable of what we term \textit{open-weight OOD detection} are of paramount importance. 

\begin{figure}
    \centering
    \includegraphics[width=\linewidth]{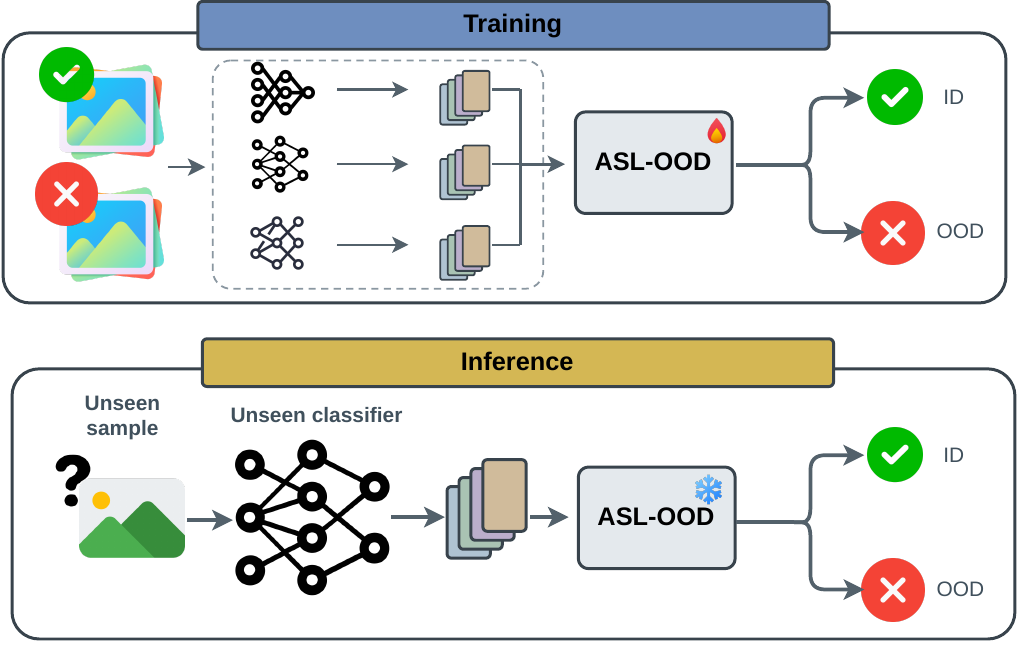}
    \caption{\textbf{We propose activation space learning and use full activation traces as a data modality.} 
    By pre-training on ID and OOD activations from open-source classifiers, we learn a generalizable representation of normal model behavior that transfers zero-shot to unseen seeds, training datasets, architectures, and tasks. 
    }
    \label{fig:teaser}
\end{figure}

At the same time, however, there are large repositories of open-source models available with information about their training data, from which patterns of normal model behavior could be derived.
Still, these are currently unexploited, and current methods for open-weight OOD detection largely rely on hand-crafted heuristics to separate seen from unseen classes, such as classifiers assigning lower maximum softmax probabilities to OOD samples~\cite{hendrycks2016baseline} or the gap between the maximum logit and the remaining logits being larger for ID samples~\cite{liang2026revisiting}.
While these heuristics work well in some settings, they do not perform consistently well across various random initializations, architectures, datasets, and tasks, as we show in our experimental evaluation.   
Discovering these general failure patterns from open-source models instead would create a model capable of OOD detection for unseen networks with better performance than manually designed heuristics. 
Therefore, we aim to go beyond heuristics and try to learn these regularities, thereby asking the question:
\textit{Can we learn a generalizable representation of normal model behavior that transfers across networks?}

In this paper, we show that this is indeed possible. To achieve this, we propose \textbf{activation space learning} (ASL): the use of full activation traces across models as a data modality. Building on this, we propose \method, which uses ASL to learn a generalizable model for open-weight OOD detection. 
\method is a transformer network that operates on tokenized activation windows of arbitrary classifiers. By training on a classifier zoo with both ID and OOD inputs, it learns to recognize when samples are processed appropriately. At inference time, \method can detect OOD samples zero-shot for any combination of model and input, even for unseen random seeds, training datasets, and architectures, as shown in \cref{fig:teaser}.

We evaluate \method against eight baselines on a series of increasingly challenging experiments, moving from unseen initializations to unseen tasks. Throughout, \method demonstrates impressive performance. For instance, on the Near-OOD CIFAR10:TinyImageNet experiment, our method outperforms the strongest baseline by 17.6 FPR, despite never seeing either dataset during training.
Overall, our results show that our method can learn the structure of processing normal samples, thereby demonstrating the success of ASL for representing model behavior. 
In short, our main contributions are:
\begin{itemize}
    \item We propose \textit{activation space learning}, a new paradigm which uses full activation traces as a data modality.
    \item We create \method, a method that uses ASL for open-weight OOD detection in unseen models.
    \item We show that \method outperforms strong baselines. 
\end{itemize}

\section{Related Work}

\subsection{Out-of-distribution detection}

OOD detection has been approached in many different ways.
For instance, post-hoc feature-based methods model the training feature distribution and score incoming test samples with distance measures such as the Mahalanobis~\cite{lee2018simple,muller2025mahalanobis++} or kNN distance~\cite{sun2022out}, whereas training-based methods, such as those using outlier exposure~\cite{hendrycks2018deep,du2022towards,du2024dream,doorenbos2024non}, train of fine-tune the target classifier with a form of regularization that aims to improve OOD detection at inference time. 
While effective, all these methods require ID training data to perform, thereby limiting their broader applicability. 
Similarly, another line of work uses the multi-modal capabilities of large vision-language models for zero-shot or few-shot OOD detection by measuring similarity of image features to the text embeddings of their corresponding labels~\cite{ming2022delving,miyai2023locoop}.
As a result, the success of these methods depends on whether the labels are appropriately descriptive and whether the pre-trained model understands and maps these concepts appropriately. 

In contrast, methods capable of open-weight OOD detection do so without access to training samples or class labels, making them more general and applicable to a larger range of scenarios. In this space, current methods are based on handcrafted rules operating on properties for which no data or label information is needed, such as the softmax probabilities~\cite{hendrycks2016baseline,liang2018enhancing}, logits~\cite{hendrycks2019scaling,liang2026revisiting}, or gradients w.r.t. a uniform output distribution~\cite{huang2021importance}. 
While these works do also observe that internal activations of neural networks display highly distinctive signature patterns for OOD distributions~\cite{sun2021react}, they fall short of learning this general behavior across networks.
Therefore, instead of manually designing such rules, we learn normal behavior from a zoo of open-source classifiers and apply this zero-shot to new classifiers and samples.

\subsection{Meta-learning and Hyper-learning}

Methodologically, most similar to our proposed ASL is the field of weight space learning, which aims to learn hyper-representations~\cite{schurholt2021self} of neural network weights. These representations, in turn, can be used for various tasks such as predicting the accuracy, generalization gap, and fine-tuned performance of networks~\cite{schurholt2022hyper,schurholt2024towards}.
Similarly, ASL is related to the field of meta-learning~\cite{vettoruzzo2024advances,woerner2026universal}. 
Like weight space learning, meta-learning uses learned parameter priors or conditioning on task examples to quickly adapt to new tasks.
A third direction operates on gradients instead of weights, for example, to learn how to optimize a network or estimate loss landscape properties~\cite{gelberg2026gradmetanet}. 
Recently, methods in these fields have moved towards architecture-agnostic versions that can operate across networks~\cite{falk2025learning}.
We build upon these, and, to the best of our knowledge, we are the first to explore this to learn representations of full activations rather than weights. 

By doing so, rather than learning hyper-representations of neural network weights, our method is closer in spirit to hyper-features in dense prediction tasks. For instance, \citet{luo2023diffusion} aggregate the information across layers for a single pixel to increase semantic keypoint correspondences. However, these methods are limited to a single network architecture, and focus on a different task: enhancing pixelwise features with multi-scale information. As such, they are hyper-representations of features \textit{within} a network. In contrast, we propose ASL as a model-agnostic way to learn representations of behavior \textit{across} networks.

\section{Method}

Despite their different architectures, configurations, and training datasets, deep learning models exhibit remarkably similar properties across the board, for example, when it comes to their behavior on ID versus OOD samples. 
With activation space learning, we propose a framework that enables us to learn these relations in a fully data-driven way. 

\begin{figure*}
    \centering
    \includegraphics[width=0.8\linewidth]{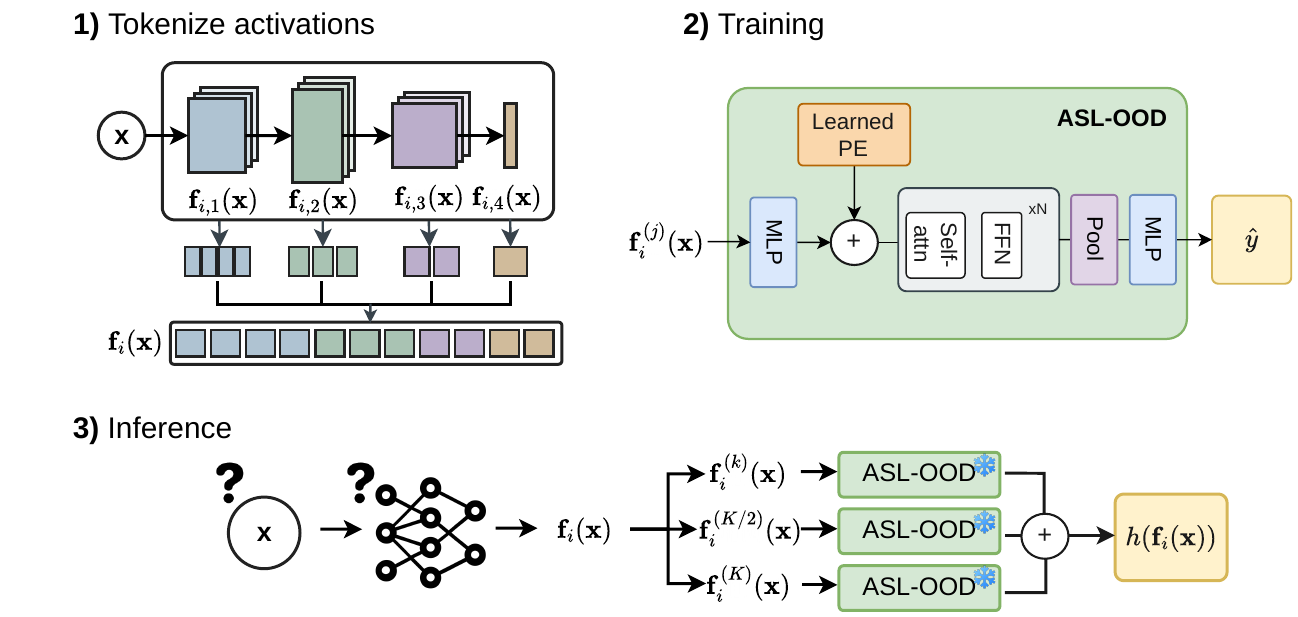}
    \caption{\textbf{Overview of activation space learning and \method.} 
    1) We extract full activation traces from open-source models for both ID and OOD samples, which are then tokenized. 2) We train \method to distinguish between ID and OOD activations. 
    3) During inference, \method predicts whether an unseen model is fit to process an unseen test sample, shown here with $p=3$.}
    \label{fig:method}
\end{figure*}

We assume access to a heterogeneous model zoo of $N$ trained neural network classifiers $\{f_{i},\mathcal{D}_i\}_{i=1}^N$, each optimized on its respective training dataset $\mathcal{D}_i$ with its own configuration.
For any sample $\x$, we construct its full activation trace with regard to a model $f_i$ by collecting the output of every learnable layer $\ell$ in the network, leading to a collection of feature maps $\{\mathbf{f}_{i,\ell}(\x)\}_{\ell=1}^L\in \mathcal{F}$, where $\mathbf{f}_{i,\ell}(\x)$ is the output of the $\ell$-th layer of model $f_i$. %
These collections in $\mathcal{F}$ are the modalities on which ASL operates. 
Specifically, we will use ASL to obtain a function $h:\mathcal{F}\to \mathbb{R}$ that determines whether a full activation trace comes from a sample that is ID or OOD for a particular model.
We describe how we process these diverse collections into a format fit for learning and their subsequent use for open-weight OOD detection in detail below, with an overview of the full framework shown in \cref{fig:method}.

\subsection{Activation space learning}

Learning from these full activation traces presents two primary challenges. 
First, the activations for different samples can be highly heterogeneous due to differences in model architecture, and second, the raw dimensionality of samples can be very high, especially for deep networks. 
To mitigate these and construct a representation suitable for optimization, we take inspiration from previous work in weight space learning~\cite{schurholt2024towards} and tokenize the activations in a model-agnostic way. 

We start by flattening the activation tensors of each layer along their first dimension. 
That is, for an $n$-dimensional activation tensor $\mathbf{f}'_{i,\ell}(\x) \in \mathbb{R}^{c_{1}\times c_{2}\times\cdots \times c_{n}}$ with $c_1$ channels, we reshape the tensor to $\mathbf{f}_{i,\ell}(\x) \in \mathbb{R}^{c_{1}\times c_{r}}$, with $c_r=\prod_{j=2}^{n} c_j$. 
Then, we slice $\mathbf{f}_{i,\ell}(\x)$ row-wise into fixed-width tokens of size $d$. 
As a result, for cases where $c_r>d$, the activations of a layer are split into multiple tokens, while for cases where $c_r < d$ we use zero-padding to fill the remaining dimensions. 
After tokenizing all layers, the tokens are stacked to get the tokenized full activation representation $\mathbf{f}_i(\x) \in \mathbb{R}^{K\times d}$.

However, even with tokenization, the highly heterogeneous nature of this data makes learning difficult. Therefore, we propose several strategies to make learning tractable.
One aspect is that the activations of different networks have vastly different scales, creating the need for some form of normalization. Typically, normalization is done using the statistics from normal training samples.
Yet, since we do not have access to training samples for models at inference time, we can not normalize the activations in this way.
For this reason, we propose \textit{weight-based normalization}, which is a key factor in making ASL work.

Weight-based normalization normalizes activations based on the $L_2$ norm of the corresponding weights. These weights are, for example, the convolutional filter that produced the activations.
Specifically, we can attribute each row $j$ of the reshaped tensor $\mathbf{f}_{i,\ell, j}(\x) \in \mathbb{R}^{c_{r}}$ to a set of weights $\mathbf{w}_{i,\ell, j}$.
Then, we divide the resulting activations by the norm of the weights to obtain the weight-normalized activations, 
\begin{equation}
    \hat{\mathbf{f}}_{i,\ell,j}(\x) = \frac{\mathbf{f}_{i,\ell,j}(\x)}{\|\mathbf{w}_{i,\ell,j}\|_2 + \epsilon}.
\end{equation}
In doing so, we can consider activations relative to the typical scale of normal features without using any training data.
Note that this normalization is done per row before slicing the features into tokens. 
As we show in the ablation studies in \cref{sec:abl}, this process stabilizes learning and greatly improves performance. 

Besides activation scale, another factor that strongly varies between classifiers is their architectures and sizes. To unify input shapes and make optimization feasible for any network size, we uniformly sample token windows of length $w$ rather than operating on the entire network at once.
We represent windows sampled from location $j$ as $\mathbf{f}^{j}_i(\x) \in \mathbb{R}^{w\times d}$.
Furthermore, we find that earlier layers provide less useful information. Hence, we only sample token windows starting from layers deeper than a fraction $k$ of the network. 

A consequence of working on token windows is that global positional information gets lost. 
To counteract this, one option is to combine each token with its explicit position in the network architecture. However, different networks have different sizes, and exact positions within a layer are arbitrary. Moreover, we find that the relative depth of an activation matters more than its absolute depth. 
For instance, the activations of a classifier at layer 9 of a 10-layer network should be assigned the same relative position as layer 90 of a 100-layer network, rather than considering their absolute indices. 
Therefore, we consider the global layer positions and scale the positions of each activation to lie in the $[0, 1]$ range, which additionally allows generalizing to architectures deeper than those seen during training. We validate this in the ablation studies.

\subsection{ASL for open-weight OOD detection}

We now describe how we use ASL to build $h$ in a way that enables open-weight OOD detection in unseen networks. 
Recall that the training data of the models in $\{f_{i},\mathcal{D}_i\}_{i=1}^N$ are available. Then, we can also create OOD samples for a model $f_i$ by taking a sample from the training data of a different model $f_j$, ensuring $D_i \neq D_j$.
Using these, we construct binary labels $y \in \{0, 1\}$ for each activation representation $\mathbf{f}_i(\x)$.
Following convention, we set $y=1$ if $\x$ was drawn from the same distribution as $\mathcal{D}_i$ for a model $f_i$, and $y=0$ otherwise, i.e., $\x$ is OOD. 
Rather than learning $h$ directly, we train a model operating on the token windows $g_\theta:\mathbb{R}^{w\times d}\to\mathbb{R}$ that predicts the logit of a window being ID/OOD for a model. To implement $g_\theta$, we introduce our method \method. 

We design \method as a transformer model that operates on the tokenized activation sequences. 
First, we project each token into the latent dimensionality of the transformer with a small MLP, after which the normalized layer positions are fed into a learned positional encoding and added to the tokens. 
Then, a series of transformer encoder layers process the projected tokens.
After the transformer layers, the model averages the token features and predicts a single scalar OOD score through a small MLP head.
We optimize \method with the standard binary cross-entropy loss to match its predictions $\hat{y} = g_\theta(\mathbf{f}^{j}_i(\x))$ to the binary label $y$.

Despite its simplicity, the above design can lead to training instabilities due to sampling random activation token sequences from random classifiers, trained on random datasets.
Therefore, we introduce two additional strategies to stabilize training. 
First, we keep a copy of the transformer network, updated with exponential moving averaging (EMA) with weight $\alpha$, to reduce the influence of noise. This EMA network is used for evaluation.
Second, we ensure that the model sees activations of both ID and OOD samples at the same window locations in each batch. This enforces \method to focus on actual differences in model behavior, rather than uninformative shortcuts resulting from activations coming from different layers, thereby stabilizing the training.
We show the benefits of both of these design choices in the ablation studies.

Besides stabilizing training, learning from full activations is also inherently computationally intensive, as it requires computing and/or storing full activation traces for every sample and network combination. As the total number of samples is very large (number of models $\times$ number of ID + OOD samples), we opt to obtain activations in an online manner.
To make this computationally manageable, we make several optimizations for more efficient data loading and training.
First, we run inference for multiple samples per loaded classifier to obtain multiple full activation traces in a single forward pass.
These samples consist of half ID and half OOD to balance the training.
Then, we combine the activations of multiple classifiers into a single batch.
As such, a batch size of $128$ could, for instance, consist of $4$ different classifiers with $32$ activations each. The samples used per classifier are different and depend on what is ID/OOD for the respective model.
Second, we cache the weights used for normalizing the activations. Third, we create a shared cache of the most recent datasets that can be used by all samples to avoid re-initializing datasets.

\textbf{Inference}
After training, we can combine predictions of $g_\theta$ on different windows to approximate $h$ and determine zero-shot whether unseen models are fit to process a certain sample or not. 
While \method receives randomly sampled windows of the activation representations during training, we use a deterministic way to score an activation trace at inference time. To do so, we use a windowing-based approach. Specifically, we select $p$ windows from equidistant locations of the activation trace (after excluding the early layers), $P=[1, \lfloor\frac{K}{p}\rceil,\ldots, K)$, where $p$ is a hyperparameter of our method. We evaluate \method on all windows and average the predicted ID/OOD logit for the final score,
\begin{equation}
    h(\mathbf{f}_i(\x))= \frac{1}{p}\sum_{j\in P}  g_\theta(\mathbf{f}^{j}_i(\x)). 
\end{equation}
A higher $p$ uses more windows and leads to better performance, but comes at an increase in computational cost.

\section{Experiments}

\textbf{Datasets.}
We use a suite of benchmarks for our experiments. These are CIFAR10 and CIFAR100~\cite{alex2009learning}, SVHN~\cite{netzer2011reading}, STL10~\cite{coates2011analysis}, MNIST~\cite{lecun1998gradient}, TinyImageNet~\cite{le2015tiny}, and Fashion-MNIST~\cite{xiao2017/online} for the small-scale experiments, and Imagenet10, Imagenet20, and Imagenet100~\cite{deng2009imagenet}, Places~\cite{zhou2016places}, iNaturalist~\cite{van2018inaturalist}, DTD~\cite{cimpoi2014describing}, Food101~\cite{bossard2014food}, RESISC45~\cite{cheng2017remote}, and NINCO~\cite{bitterwolf2023or} for the high-resolution experiments on natural images, and an additional experiment on retinal fundus images~\cite{yuruk2026age} and chest X-rays~\cite{kermany2018identifying}.
Within experiments, all datasets use the same preprocessing pipeline to avoid shortcuts. We report the standard AUC and FPR95 metrics to measure the OOD detection performance.
Throughout this paper, we denote by \textless \textit{ID dataset}\textgreater:\textless \textit{OOD dataset}\textgreater, e.g., CIFAR10:SVHN, an experiment where the task is to identify ID from OOD samples from a classifier trained on \textit{ID dataset}.

\textbf{Model zoo.}
We create a zoo of classifiers by training $15$ classifiers on each dataset listed above, with every run using a randomly selected seed and hyperparameters such as batch size, learning rate, and weight decay, chosen from a set of options described in the supplementary material. 
All models are randomly initialized and trained from scratch to ensure variety. No classifier used for training or validation of \method is used in the evaluation.

\textbf{Baselines.}
We compare our method against eight OOD detection baselines that are applicable in the open-weight setting: MSP~\cite{hendrycks2016baseline}, Energy~\cite{liu2020energy}, MaxLogit~\cite{hendrycks2019scaling}, GEN~\cite{liu2023gen}, LogitGap~\cite{liang2026revisiting}, GradNorm~\cite{huang2021importance}, ASH~\cite{djurisic2022extremely}, and SCALE~\cite{xu2024scaling}. 
For methods that require hyperparameters, e.g., LogitGap, ASH, and SCALE, we perform a sweep to find the optimal values on the same data used to train \method.
Our setting implies we exclude methods such as Mahalanobis++~\cite{muller2025mahalanobis++}, as they require model-specific ID training data and can therefore not be applied in an open-weight setting. 

\textbf{Implementation details.}
We extract activations from convolutional, fully connected, and LayerNorm layers. For attention layers, we use the activations after the final linear projection.
We use a learning rate of $0.0001$, skip the first $70\%$ of layers with $k=0.7$, and process $1024$-token windows with token size $65$.
We use an exponential moving average with an update parameter of $\alpha=0.99$, and evaluate the model with the highest validation AUC with $p=5$ evenly spaced windows during evaluation. 
Full details are provided in the supplementary material.

\subsection{Main results}
We perform a series of increasingly difficult experiments to verify the strong performance and flexibility of \method for open-weight OOD detection.

\begin{table}[t]
    \centering
    \resizebox{\linewidth}{!}{
    \begin{tabular}{l|cc|cc}
        \topline
        \multirow{2}{*}{\textbf{Method}} & \multicolumn{2}{c|}{\textbf{C10:SVHN}} & \multicolumn{2}{c|}{\textbf{SVHN:C10}} \\
        \cline{2-5}
        & FPR ($\downarrow$) & AUC ($\uparrow$) & FPR($\downarrow$) & AUC ($\uparrow$)\\
        \hline
        MSP~\cite{hendrycks2016baseline} & 21.9 & 92.3 & 16.9 & 95.6 \\
        Energy~\cite{liu2020energy} & 26.4 & 92.5 & 20.0 & 95.8 \\
        MaxLogit~\cite{hendrycks2019scaling} & 26.3 & 92.4 & 20.0 & 95.7 \\
        GEN~\cite{liu2023gen} & 21.9 & 92.2 & 16.9 & 95.6 \\
        LogitGap~\cite{liang2026revisiting} & 22.8 & 93.0 & 16.5 & 96.1 \\
        GradNorm~\cite{huang2021importance} & 92.5 & 54.1 & 93.2 & 65.7 \\
        ASH~\cite{djurisic2022extremely} & 51.9 & 89.3 & 47.3 & 92.3 \\
        SCALE~\cite{xu2024scaling} & 43.0 & 90.0 & 33.9 & 93.4 \\
        \rowcolor{orange!30!white} \textbf{\method} (ours) & \textbf{2.6} & \textbf{99.4} & \textbf{4.0} & \textbf{99.0} \\
        \bottomline
    \end{tabular}
    }
    \caption{\textbf{Evaluating methods on unseen ResNet18 models.} Results averaged over 5 unseen checkpoints. \method learns a generalizable representation that transfers to unseen models.}
    \label{tab:unseen_models}
\end{table}

\begin{table*}[t]
    \centering
    \begin{tabular}{l|cccc|cccc}
        \topline
         & \multicolumn{4}{c|}{\textbf{Near-OOD}} & \multicolumn{4}{c|}{\textbf{Far-OOD}} \\
         & \multicolumn{2}{c}{CIFAR10:TIN} & \multicolumn{2}{c|}{CIFAR100:TIN} & \multicolumn{2}{c}{CIFAR100:DTD} & \multicolumn{2}{c|}{CIFAR100:F-MNIST} \\
        \cline{2-9}
        & FPR ($\downarrow$) & AUC ($\uparrow$) & FPR ($\downarrow$) & AUC ($\uparrow$)& FPR($\downarrow$) & AUC ($\uparrow$) & FPR($\downarrow$) & AUC ($\uparrow$)\\
        \hline
        MSP~\cite{hendrycks2016baseline} & 51.0 & 85.5 & 50.1 & 81.8 & 59.1 & 80.9 & 37.1 & 87.6 \\
        Energy~\cite{liu2020energy} & 57.8 & 85.8 & 42.2 & 86.0 & 53.0 & 83.8 & 28.1 & 90.4 \\
        MaxLogit~\cite{hendrycks2019scaling} & 57.8 & 85.8 & 42.4 & 85.4 & 53.7 & 83.4 & 29.2 & 90.2 \\
        GEN~\cite{liu2023gen} & 51.0 & 85.4 & 50.1 & 76.6 & 59.1 & 75.1 & 39.4 & 79.4 \\
        LogitGap~\cite{liang2026revisiting} & 46.2 & 86.5 & 44.4 & 84.9 & 53.4 & 83.1 & 29.0 & 90.2 \\
        GradNorm~\cite{huang2021importance} & 83.5 & 60.4 & 80.2 & 73.2 & 82.6 & 76.4 & 62.4 & 84.8 \\
        ASH~\cite{djurisic2022extremely} & 64.8 & 83.9 & 47.5 & 84.6 & 48.7 & 86.0 & 26.8 & 91.5 \\
        SCALE~\cite{xu2024scaling} & 59.9 & 85.0 & 45.9 & 84.8 & 50.2 & 85.5 & 26.7 & 91.5 \\
        \rowcolor{orange!30!white} \textbf{\method} (ours) & \textbf{28.6} & \textbf{92.4} & \textbf{42.0} & \textbf{88.2} & \textbf{13.9} & \textbf{97.3} & \textbf{17.0} & \textbf{96.1} \\
        \bottomline
    \end{tabular}
    \caption{\textbf{Evaluating methods on unseen ResNet18 models \& datasets.} Results averaged over 5 unseen checkpoints. Our proposed \method learns a generalizable OOD representation that transfers to unseen models and datasets.}
    \label{tab:unseen_datasets}
\end{table*}

\begin{table*}[t]
    \centering
    \begin{tabular}{l|cccccccc}
        \topline
         & \multicolumn{2}{c}{\textbf{iNaturalist}} & \multicolumn{2}{c}{\textbf{ImageNet10}} & \multicolumn{2}{c}{\textbf{DTD}} & \multicolumn{2}{c}{\textbf{NINCO}}  \\
        \cline{2-9}
        & FPR ($\downarrow$) & AUC ($\uparrow$) & FPR($\downarrow$) & AUC ($\uparrow$)& FPR($\downarrow$) & AUC ($\uparrow$)& FPR($\downarrow$) & AUC ($\uparrow$)\\
        \hline
        MSP~\cite{hendrycks2016baseline} & 85.5 & 58.5 & 80.1 & 70.6 & 78.9 & 70.2 & 76.0 & 69.0 \\
        Energy~\cite{liu2020energy} & 83.0 & 62.0 & 79.7 & 75.1 & 70.6 & 80.7 & 77.9 & 76.9 \\
        MaxLogit~\cite{hendrycks2019scaling} & 83.7 & 61.6 & 79.2 & 74.9 & 71.0 & 79.5 & 76.8 & 75.9 \\
        GEN~\cite{liu2023gen} & 84.9 & 58.3 & 79.6 & 61.2 & 79.0 & 61.1 & 75.6 & 60.7 \\
        LogitGap~\cite{liang2026revisiting} & 82.1 & 60.6 & \textbf{75.3} & \textbf{75.6} & 71.7 & 77.0 & 75.4 & 74.4 \\
        GradNorm~\cite{huang2021importance} & 80.4 & 69.8 & 94.3 & 49.5 & 96.1 & 59.1 & 88.8 & 61.2 \\
        ASH~\cite{djurisic2022extremely} & 72.2 & 73.1 & 79.0 & 74.1 & 55.9 & 86.4 & 68.5 & 79.6 \\
        SCALE~\cite{xu2024scaling} & 74.7 & 71.4 & 78.7 & 74.8 & 59.2 & 85.2 & 69.4 & 79.2 \\
        \rowcolor{orange!30!white} \textbf{\method} (ours) & \textbf{43.1} & \textbf{89.5} & 79.7 & 73.2 & \textbf{23.5} & \textbf{95.3} & \textbf{58.4} & \textbf{87.2} \\
        \bottomline
    \end{tabular}
    \caption{\textbf{Evaluating methods on unseen ResNet18 models \& datasets with high-resolution datasets.} Results averaged over 5 unseen checkpoints with Places as the ID. \method also achieves strong performance on unseen models and high-resolution datasets.}
    \label{tab:unseen_datasets_hires}
\end{table*}

\subsubsection{Unseen models}
As a motivating experiment, we start by showing that full activation traces are a data modality suitable for learning and \method can generalize to models trained with different initializations and training hyperparameters. 
For this, we consider classifiers trained on two datasets, CIFAR10 and SVHN. Using both datasets, we train \method to distinguish ID and OOD activations. As such, we train \method to distinguish CIFAR10 (ID) from SVHN (OOD) activations from networks trained on CIFAR10, and SVHN (ID) from CIFAR10 (OOD) activations from networks trained on SVHN, which prevents methods from picking up OOD samples by image structure alone.
Then, at inference time, we assess whether \method can be used to successfully distinguish activations of \textit{unseen} ID and OOD samples for \textit{unseen} classifiers trained on either CIFAR10 or SVHN. 
Note that we do not provide any information about which dataset the model was trained on.

We train \method on 10 classifiers for both datasets, and show the average results for five unseen classifiers in \cref{tab:unseen_models}. We find that our method strongly outperforms the baselines in both cases, with improvements of 19.3 and 12.5 FPR over the next-best baselines, GEN/MSP and LogitGap.
These results already show that \method can generalize to the activations of unseen classifiers with different training parameters and initializations. Notably, this is achieved without the model alignment step done in some weight space learning works~\cite{schurholt2024towards}. This shows that networks exhibit common activation characteristics across training runs when processing normal and abnormal samples, which ASL can exploit.

\begin{table*}[t]
    \centering
    \resizebox{\textwidth}{!}{
    \begin{tabular}{l|cc|cc|cc|cc|cc}
        \topline
         & \multicolumn{2}{c|}{\textbf{ResNet18}} & \multicolumn{2}{c|}{\textbf{ResNet34}} & \multicolumn{2}{c|}{\textbf{ResNeXt50}} & \multicolumn{2}{c|}{\textbf{Swin-T}} & \multicolumn{2}{c|}{\textbf{ViT-B16}} \\
        \cline{2-11}
        & FPR ($\downarrow$) & AUC ($\uparrow$) & FPR($\downarrow$) & AUC ($\uparrow$)& FPR($\downarrow$) & AUC ($\uparrow$) & FPR($\downarrow$) & AUC ($\uparrow$) & FPR($\downarrow$) & AUC ($\uparrow$)\\
        \hline
        MSP~\cite{hendrycks2016baseline} & 21.9 & 92.3 & 26.8 & 91.9 & 29.9 & 89.8 & 60.5 & 74.3 & 54.8 & 73.8 \\
        Energy~\cite{liu2020energy} & 26.4 & 92.5 & 33.4 & 91.8 & 31.9 & 90.7 & 42.6 & 81.4 & 42.3 & 80.8 \\
        MaxLogit~\cite{hendrycks2019scaling} & 26.3 & 92.4 & 33.4 & 91.7 & 32.0 & 90.7 & 42.8 & 81.3 & 42.3 & 80.2 \\
        GEN~\cite{liu2023gen} & 21.9 & 92.2 & 26.8 & 91.8 & 29.9 & 89.8 & 60.5 & 74.3 & 54.8 & 73.8 \\
        LogitGap~\cite{liang2026revisiting} & 22.8 & 93.0 & 26.0 & 92.7 & 29.1 & 91.0 & 50.2 & 79.2 & 52.1 & 76.3 \\
        GradNorm~\cite{huang2021importance} & 92.5 & 54.1 & 94.9 & 50.8 & 84.3 & 58.7 & 99.7 & 44.6 & 66.9 & 72.8 \\
        ASH~\cite{djurisic2022extremely} & 51.9 & 89.3 & 53.6 & 87.3 & 39.5 & 89.2 & 44.0 & 80.7 & 43.0 & 81.0 \\
        SCALE~\cite{xu2024scaling} & 43.0 & 90.0 & 46.1 & 88.5 & 41.3 & 89.2 & 42.3 & 81.5 & \textbf{42.1} & 80.8 \\
        \rowcolor{orange!30!white} \textbf{\method} (ours) & \textbf{4.3} & \textbf{99.1} & \textbf{3.8} & \textbf{99.1} & \textbf{28.9} & \textbf{93.0} & \textbf{27.7} & \textbf{94.8} & 50.6 & \textbf{87.7} \\
        \bottomline
    \end{tabular}
    }
    \caption{\textbf{Evaluating methods on unseen architectures.} Results averaged over 5 unseen checkpoints in a hold-one-out fashion, with the architecture listed in the column being evaluated on CIFAR10:SVHN. \method also generalizes to unseen architectures.}
    \label{tab:unseen_archs}
\end{table*}

\subsubsection{Unseen datasets}
\label{sec:unseen_data}

While the previous results already show the success of ASL on unseen models, \method was still trained with samples from the ID/OOD datasets.
Therefore, we next move to open-weight OOD detection. 
In these experiments, we train \method on a set of classifiers for which the training data is available, but evaluate on models where both the ID and OOD datasets were unseen during training of \method.
We again train \method on 10 independently trained classifiers for each dataset, and conduct experiments on both low-resolution and high-resolution datasets. 
For the low-resolution experiments, we train \method on four datasets (CIFAR10, STL10, MNIST, and SVHN when CIFAR100 is the ID, CIFAR100, STL10, MNIST, and SVHN when CIFAR10 is the ID), and also on four datasets for the high-resolution experiments (Food101, ImageNet20, ImageNet100, RESISC45).
Then, after training, we evaluate whether \method can successfully distinguish ID/OOD activations of classifiers trained on datasets unseen by \method. For example, we use \method trained on Food101, ImageNet20, ImageNet100, and RESISC45 to perform open-weight OOD detection in Places:iNaturalist.
We report the results on five unseen classifiers for the low-resolution experiments in \cref{tab:unseen_datasets} and for the high-resolution experiments in \cref{tab:unseen_datasets_hires}. 

The results show that, also in these cases, \method outperforms the baselines. For instance, we beat the second-best LogitGap by 17.6 FPR on the Near-OOD CIFAR10:TIN experiment, and ASH by 34.8 FPR on the CIFAR100:DTD Far-OOD experiment (following definitions from OpenOOD~\cite{zhang2023openood}).
Similarly, in the high-resolution experiments, our method achieves the best results on three out of four datasets, while trailing the state-of-the-art by 2.4 AUC on Places:ImageNet10. In the latter experiment, all methods struggle, likely due to Places containing some environments in which ImageNet10 classes frequently appear, thus confusing the classifiers into thinking the samples are ID.
Overall, the results confirm that networks exhibit common activation characteristics when processing normal and abnormal samples regardless of training dataset and configuration, which \method can learn.

\subsubsection{Unseen architectures}
Next, we test whether \method can generalize the notion of OOD activations to new architectures. We select five architectures (ResNet18~\cite{he2016deep}, ResNet34~\cite{he2016deep}, ResNeXt50~\cite{xie2017aggregated}, ViT~\cite{dosovitskiy2020image}, and Swin-T~\cite{liu2021swin}), and train 10 checkpoints for each on both CIFAR10 and SVHN.
Then, we train \method on activations of four architectures, holding one architecture out to evaluate whether \method can correctly detect OOD samples for unseen architectures. Again, we make sure that image structure alone is not enough to detect OOD by considering classifiers trained on both datasets, similar to \cref{tab:unseen_models}.
The results in \cref{tab:unseen_archs} confirm that the representations learned by \method transfer to unseen architectures. The results are particularly strong for held-out ResNet18 and ResNet34, likely because of the inclusion of the other ResNet in the training. Still, for more distinct architectures, such as ResNeXt50 and ViT, \method is able to outperform the baselines by 2.0 and 6.7 AUC, showing that \method can learn the characteristics of processing normal samples across architectures.

\begin{table}[t]
    \centering
    \begin{tabular}{l|cc}
        \topline
         & \multicolumn{2}{c|}{\textbf{Fundus:X-ray}}  \\
        \cline{2-3}
        & FPR ($\downarrow$) & AUC ($\uparrow$)\\
        \hline
        FeatureNorm & 55.0 & 60.2 \\
        \rowcolor{orange!30!white} \textbf{\method} (ours) & \textbf{42.5} & \textbf{95.2} \\
        \bottomline
    \end{tabular}
    \caption{\textbf{Evaluating methods on an unseen task.} Results over 5 unseen checkpoints. Unlike other zero-shot methods, \method learns a generalizable representation that transfers to unseen tasks.}
    \label{tab:unseen_tasks}
\end{table}

\subsubsection{Unseen tasks}
Finally, we assess if the representations learned by \method can transfer to entirely new tasks. We test whether the \method checkpoint trained on high-resolution image classification can detect OOD samples for regression models. To do so, we tokenize the activations of a ResNet18 trained on age prediction from high-resolution retinal fundus images, and test whether \method trained on high-resolution natural images can distinguish ID (retinal fundus) from OOD (chest X-ray) samples.
We report results for \method and a feature norm baseline in \cref{tab:unseen_tasks}, as none of the open-weight OOD detection baselines are applicable beyond classification. We find that, despite not having seen activations from regression models during training, \method can still perform OOD detection successfully. Importantly, in contrast to previous methods, this is without any assumptions on the downstream task, paving the way toward generally applicable OOD detectors.

\subsection{Ablation studies}
\label{sec:abl}

\begin{figure*}[t]
  \centering
  \setlength\tabcolsep{5pt}
  \begin{tabular}{ccc}
    \includegraphics[width=0.32\linewidth]{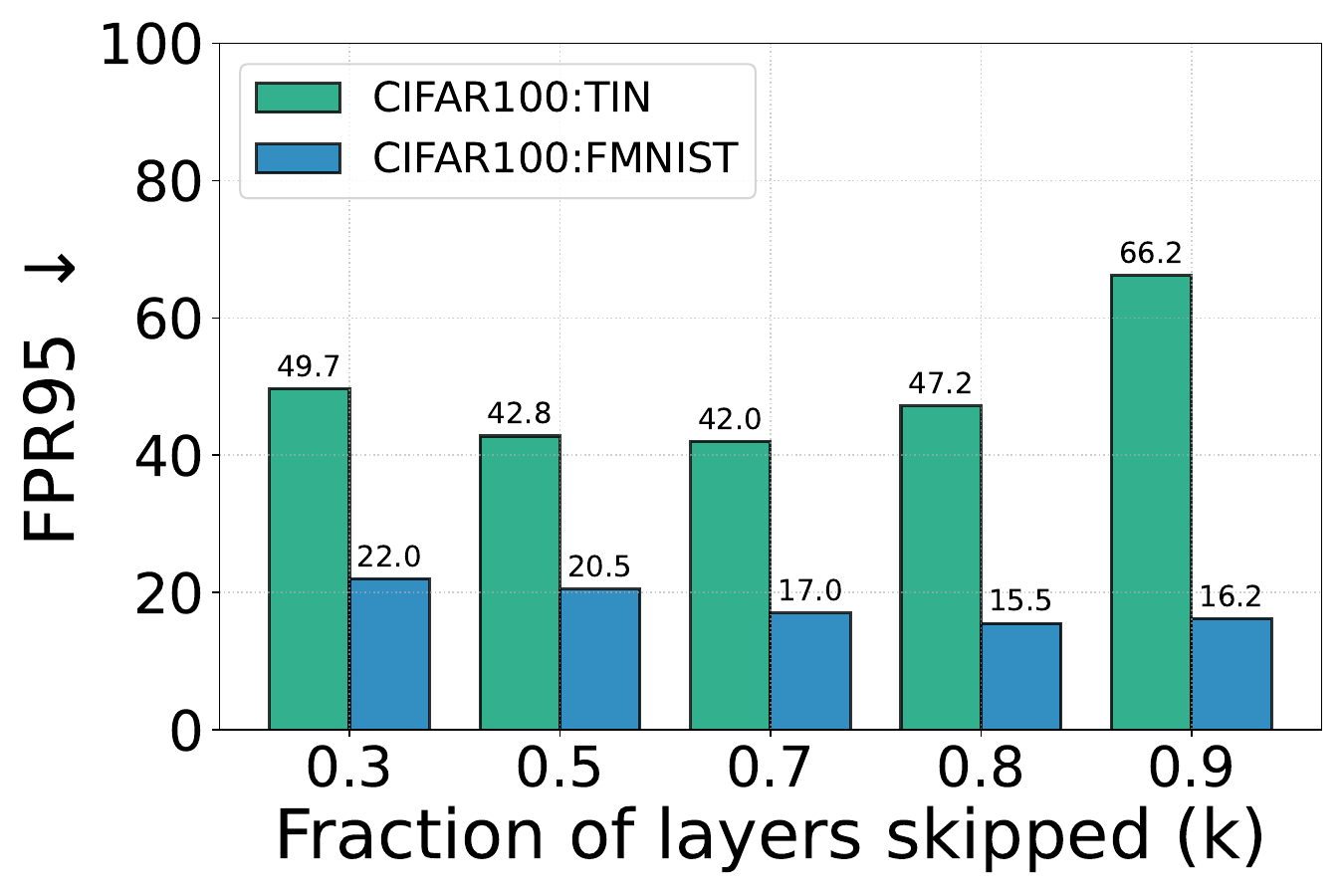} &
    \includegraphics[width=0.32\linewidth]{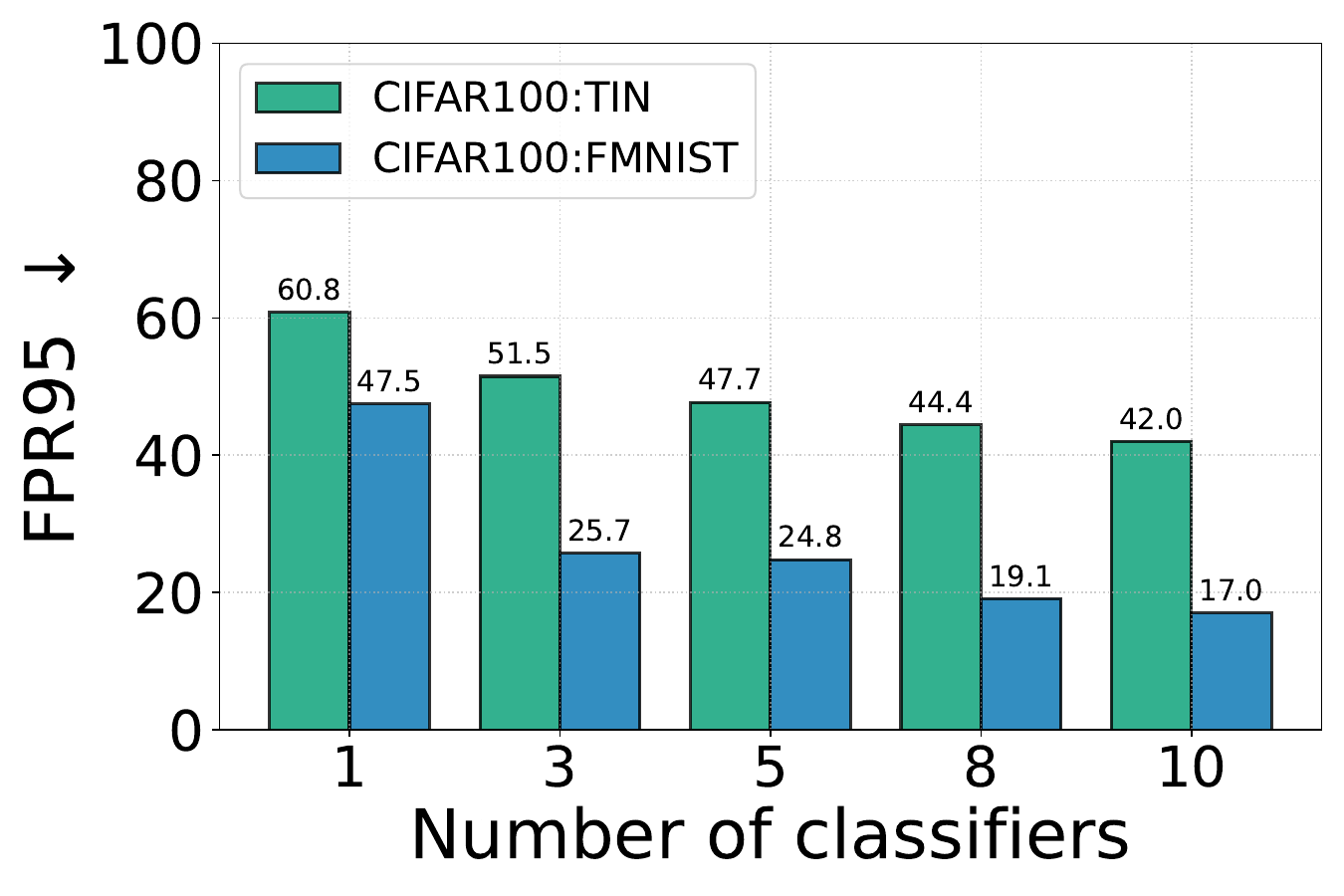} &
    \includegraphics[width=0.32\linewidth]{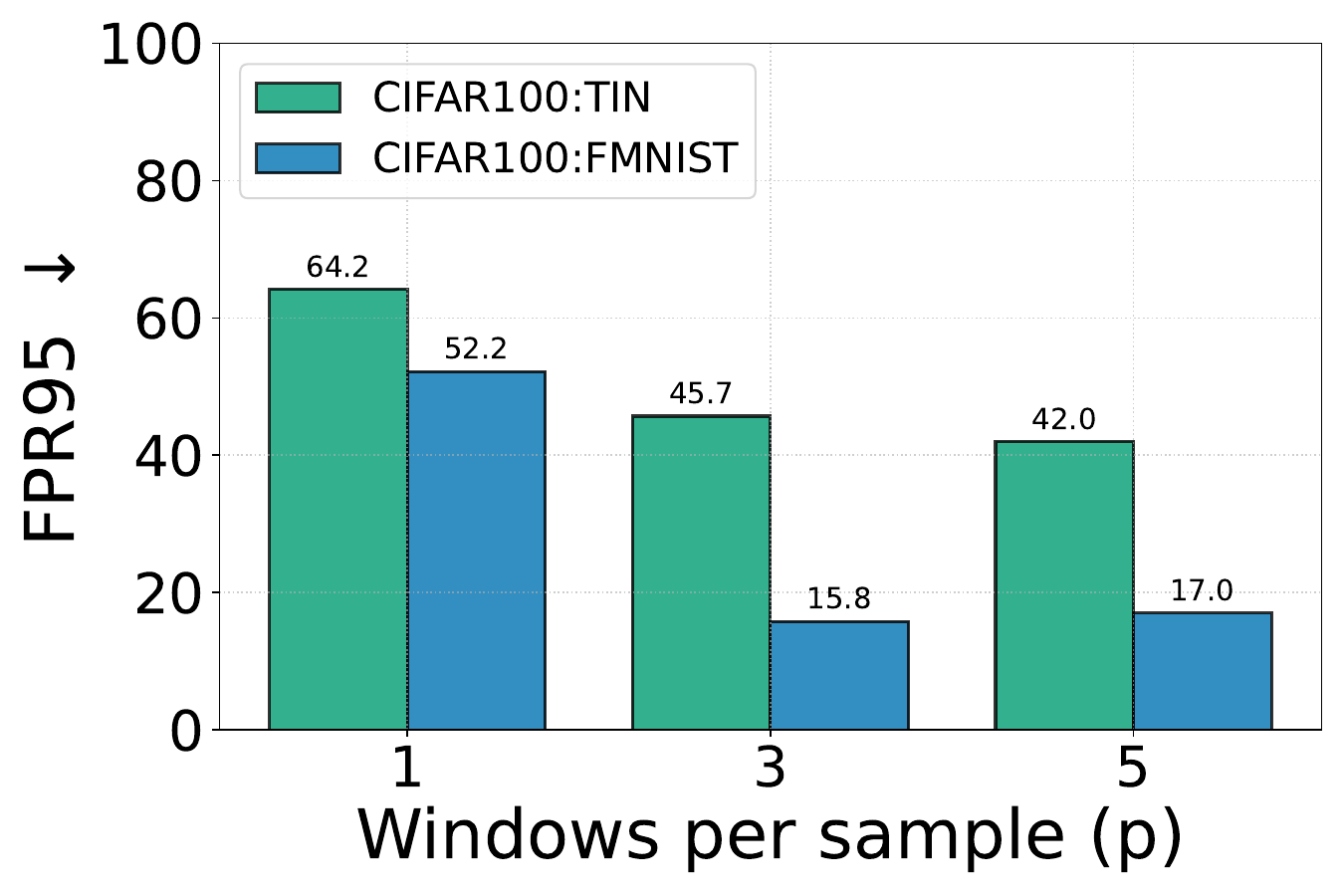} \\
  \end{tabular}
    \caption{\textbf{Ablating various aspects of \method.} \textit{Left:} Skipping the first part of the network is on average beneficial up to a certain point. We use $k=0.7$. 
    \textit{Middle:} Including more classifiers in \method training leads to better performance. \textit{Right:} Using more windows to compute the OOD score reduces average FPR at extra computational cost. We use $p=5$.}
    \label{fig:ablations}
\end{figure*}

We now turn to justifying individual design choices of our method.
We start by ablating the choice to skip the first $100k\%$ of the layers in \cref{fig:ablations} (left). We find that skipping too much or too little worsens performance on average, with a wide sweet spot around $k=0.7$.
Next, we show in \cref{fig:ablations} (middle) that including more classifiers per dataset into the training of \method enables it to learn a more general representation of correct classifier behavior: when going from including a single classifier to ten classifiers, performance steadily increases.
In \cref{fig:ablations} (right), we ablate the number of windows used during evaluation. We find that using more windows leads to better average performance, especially when going beyond one window, which shows that performance can be increased at extra computational cost.

\begin{table*}[t]
\centering
\caption{\textbf{Justifying \method design choices.} \textit{Left:} Importance of weight-based normalization, with CIFAR100 as the ID and both ID/OOD datasets unseen during training of \method. \textit{Middle:} Importance of EMA, with CIFAR100 as the ID and both ID/OOD datasets unseen during training of \method. \textit{Right:} Importance of layer rescaling when evaluating on unseen models, here ResNet34.
}
\label{tab:justifications}
\begin{minipage}[t]{0.3\textwidth}
\centering
\begin{tabular}{c|cc}
    \toprule
    & \textbf{TIN} & \textbf{FMNIST} \\
    \cline{2-2} \cline{3-3}
       & FPR ($\downarrow$) & FPR ($\downarrow$)\\
    \midrule
    No norm. & 58.6 & 47.2\\
    \rowcolor{orange!30!white} Weight norm. & \textbf{42.0}& \textbf{17.0}  \\
    Unit norm. & 60.7 & 46.3 \\
    \bottomrule
\end{tabular}
\end{minipage}%
\hfill
\begin{minipage}[t]{0.3\textwidth}
\centering
\begin{tabular}{c|cc}
    \toprule
    & \textbf{TIN} & \textbf{FMNIST} \\
    \cline{2-2} \cline{3-3}
       & FPR ($\downarrow$) & FPR ($\downarrow$)\\
    \midrule
    No EMA & 56.5 & 21.5  \\
    $\alpha=0.9$ & 57.0 & 22.9\\
    \rowcolor{orange!30!white} $\alpha=0.99$ & \textbf{42.0} & \textbf{17.0}\\
    $\alpha=0.999$ & 53.9 & 25.9 \\
    \bottomrule
\end{tabular}
\end{minipage}%
\hfill
\begin{minipage}[t]{0.3\textwidth}
\centering
\begin{tabular}{c|cc}
    \toprule
    & \multicolumn{2}{c}{\textbf{CIFAR10:SVHN}} \\
    \cline{2-3}
       & FPR ($\downarrow$) & AUC ($\uparrow$) \\
    \midrule
    No rescaling & 11.5 & 97.7 \\
    \rowcolor{orange!30!white}
    Rescaling & \textbf{5.8} & \textbf{98.6} \\
    \bottomrule
\end{tabular}
\end{minipage}
\end{table*}

\Cref{tab:justifications} (left) shows the need for activation normalization by comparing our proposed weight-based normalization to a version without normalization, and to normalizing each activation to unit-norm. Both no normalization and unit-norm normalization underperform our proposed weight-based normalization.
In \cref{tab:justifications} (middle), we show the need for EMA and study the effect of its hyperparameter $\alpha$. Using EMA with $\alpha=0.99$ leads to better results due to its capability to mitigate the noisiness inherent in the training.
To validate the importance of rescaling the layer indices to $[0, 1]$ when dealing with heterogeneous architectures, we conduct an experiment where we train \method on ResNet18 and ResNeXt50 classifiers with and without rescaling, and evaluate performance on  ResNet34. From \cref{tab:justifications} (right), we find that rescaling layers is important to achieve strong performance on unseen architectures. 
Additional ablation studies are in the supplementary material.

\subsection{Benefits over ASL baselines}

\begin{table}[t]
    \centering
    \begin{tabular}{l|cc}
        \topline
        & \multicolumn{2}{c}{\textbf{C100:TIN}} \\
        \cline{2-3}
        & FPR ($\downarrow$) & AUC ($\uparrow$) \\
        \hline
        weight-norm & 96.4 & 32.3 \\
        max-act & 50.7 & 78.4 \\
        log-reg & 43.9 & 82.0 \\
        1D-CNN & 49.1 & 86.7 \\
        \rowcolor{orange!30!white} \textbf{\method} (ours) & \textbf{42.0} & \textbf{88.2} \\
        \bottomline
    \end{tabular}
    \caption{\textbf{Evaluating \method against ASL baselines.} Results averaged over 5 unseen checkpoints. Our proposed \method goes beyond simple statistics or aggregations.}
    \label{tab:asl_baselines}
\end{table}

In contrast to previous methods, we learn normal model behavior in a completely data-driven way, rather than handcrafting heuristics. Still, this does not prevent our method from collapsing and focusing on a single property. 
To validate that this is not the case, we design several baselines that operate in activation space and analyze how they compare to \method:
\textit{weight-norm} scores samples by the weight-normalized feature norm, \textit{max-act} uses the maximum weight-normalized activation, inspired by ReAct~\cite{sun2021react}, \textit{log-reg} fits a logistic regression over 20 weight-normalized feature statistics, and \textit{1D-CNN} replaces our transformer with a CNN architecture. Learned methods are trained on the same datasets as \method. \cref{tab:asl_baselines} shows that 1) activation space learning is highly effective for open-weight OOD detection, even with simpler models, and 2) \method outperforms all of these baselines and thus learns more than simple feature statistics or combinations thereof.

\subsection{Limitations}

\method still relies on some similarities between the activations observed during training and those seen at inference time. As with any learning-based method, deviations too far outside its training domain will lead to worse results. 
For example, \method trained only on transformers lags behind the baselines when evaluating on CNNs (full details in the supplementary material).
However, the results in the previous sections on unseen models, datasets, architectures, and tasks show that this does not happen quickly.

\section{Conclusion}

We proposed activation space learning, a new learning approach that uses full activation traces as a data modality. Building on this, we created \method, a data-driven method for open-weight OOD detection. Through an extensive series of experiments and ablations, we showed its versatility and strong performance across unseen classifiers, architectures, datasets, and tasks. 
Overall, our results show that \method can perform open-weight OOD detection for networks and test samples that are both unseen during its training, with better performance than manually designed heuristics, by leveraging open-source models for which the training data is known,
and shows the benefits of representation learning in activation space to learn normal model behavior.

{
    \small
    \bibliographystyle{ieeenat_fullname}
    \bibliography{main}
}

\clearpage
\setcounter{page}{1}
\maketitlesupplementary

\section{Full implementation details}

\subsection{\method configuration}

We implement \method as a six-layer transformer, with eight attention heads per layer. The model dimensionality is $256$, projected to $128$ before obtaining the final embedding. We optimize \method with the AdamW optimizer~\cite{loshchilov2017fixing} with a learning rate of $0.0001$ and a weight decay of $0.01$. We use a batch size of $128$, consisting of 32 samples per model from 4 models.

\subsection{Baselines}
We use the default settings for MSP~\cite{hendrycks2016baseline}, Energy~\cite{liu2020energy}, MaxLogit~\cite{hendrycks2019scaling}, GEN~\cite{liu2023gen}, and GradNorm~\cite{huang2021importance}.
For the other methods, we select their best-performing hyperparameters on the same validation dataset as used by \method.
For LogitGap~\cite{liang2026revisiting}, we select $N$, which controls the fraction of top logits retained, from $\{0.2, 0.3, 0.4, 0.5\}$.
For ASH~\cite{djurisic2022extremely}, we select the pruning percentage $p$ from $\{65, 70, 75, 80, 85, 90, 95, 99\}$.
Finally, for SCALE~\cite{xu2024scaling}, we pick $p$ from $\{65, 70, 75, 80, 85, 90, 95\}$. 

The \textit{log-reg} baseline is trained on 20 statistics from windows of weight-normalized features. These are the mean and standard deviation of the mean, standard deviation, mean absolute value, $\ell_2$ norm, minimum, maximum, median and 90th percentile of absolute values, and fractions of zero and positive values.

\subsection{Model zoo training}

We train a model zoo of classifiers on the various datasets used in our work. Each classifier run uses a unique random seed, and selects a random configuration of training hyperparameters from a fixed set, which depends on the architecture. The random configurations are derived by applying multipliers to default settings used for these models.
Specifically, we adjust the base learning rate and weight decay by a factor chosen from $\{0.8, 1.0, 1.2\}$. Moreover, we select a batch size from $\{128, 256, 512\}$.
The default settings are as follows:
\begin{itemize}
    \item \textbf{ResNets.} All ResNets use SGD with a base learning rate of $0.1$, momentum of $0.9$, and weight decay of $5e^{-4}$. The learning rate is annealed with a cosine schedule. The ResNeXt model uses the same settings.
    \item \textbf{ViT.} The ViT models use Adam with a base learning rate of $1e^{-4}$ and weight decay of $0.1$. The learning rate schedule follows a linear warm-up for $10$ epochs followed by a cosine annealing schedule.
    \item \textbf{Swin-T.} The Swin models use Adam with a base learning rate of $5e^{-4}$ and weight decay of $0.05$. The learning rate schedule follows a linear warm-up for $5$ epochs followed by a cosine annealing schedule.
\end{itemize}
Following convention, the first layers of the networks are adjusted for the small-scale experiments. For instance, the first convolutional layer of the ResNets uses a reduced kernel size of $3$ with a stride of $1$.

We use 10 checkpoints for training, 5 for validation, and 5 for testing. No checkpoints overlap between the splits.
For all datasets, we partition the training images into 90\% training and 10\% validation subsets and use the test set for testing.

\section{Additional results}

\begin{table}[t]
    \centering
    \caption{\textbf{Evaluating methods on unseen architecture families.} Results averaged over 5 unseen checkpoints. \method generalizes to unseen model families and is competitive with the strongest baselines.}
    \label{tab:unseen_arch_fams}
    \resizebox{\linewidth}{!}{
    \begin{tabular}{l|cc|cc}
        \topline
         & \multicolumn{2}{c|}{\textbf{Trans. to CNNs}} & \multicolumn{2}{c|}{\textbf{CNNs to Trans.}}\\
         \cline{2-5}
        & FPR ($\downarrow$) & AUC ($\uparrow$) & FPR($\downarrow$) & AUC ($\uparrow$)\\
        \hline
        MSP & 32.3 & 89.1 & 57.8 & 73.8 \\
        Energy & 38.2 & 88.6 & 43.6 & 79.8 \\
        MaxLogit & 38.2 & 88.5 & 43.4 & 79.7 \\
        GEN & 32.3 & 89.1 & 57.8 & 73.7 \\
        LogitGap & 33.5 & \textbf{89.6} & 51.7 & 76.8 \\
        GradNorm & 80.3 & 57.9 & 82.2 & 58.2 \\
        ASH & 49.1 & 86.9 & 44.3 & 79.4 \\
        SCALE & 92.3 & 32.9 & \textbf{43.2} & 79.8 \\
        \rowcolor{orange!30!white} \textbf{\method} (ours) & \textbf{28.7} & 88.5 & 55.3 & \textbf{86.3} \\
        \bottomline
    \end{tabular}
    }
\end{table}

\subsection{Generalizing to unseen model families}
We test in \cref{tab:unseen_arch_fams} whether \method trained on only CNNs can generalize to transformer models and vice versa, on the CIFAR10:SVHN experiment following the protocol from \cref{tab:unseen_archs} but training for 15 epochs, as we observe faster overfitting in this scenario.
While \method slightly lags behind the strongest baselines in AUC from transformers to CNNs, it does achieve the lowest FPR. The opposite trend holds when generalizing from CNNs to transformers, with \method reaching the best AUC but worse FPR. Overall, these results show \method is still competitive in these scenarios and can perform OOD detection for entirely new architecture families.

\subsection{Additional ablation studies}

\begin{table}[t]
\begin{center}
\caption{\textbf{Validating the benefit of including ID and OOD activations from the same positions.} We show results with CIFAR100 as the ID and both ID/OOD datasets unseen during training of \method. 
}
  \begin{tabular}{c|cc}
    \toprule
       & \textbf{TIN} & \textbf{FMNIST} \\
    \cline{2-2} \cline{3-3}
       & FPR ($\downarrow$) & FPR ($\downarrow$)\\
    \midrule
    No matching & 52.3 & 29.9\\
\rowcolor{orange!30!white} Matching & \textbf{42.0} & \textbf{17.0}\\
   \hline
\end{tabular}
\label{tab:matching_id_ood}
\end{center}
\end{table}

\textbf{Benefit of joint window sampling.}
\Cref{tab:matching_id_ood} shows that ensuring the ID and OOD samples of the same classifier in a batch use the same window locations leads to better results. This is due to preventing \method from focusing on shortcuts resulting from activations coming from different layers, thereby stabilizing the training.

\begin{figure}
    \centering
    \includegraphics[width=0.95\linewidth]{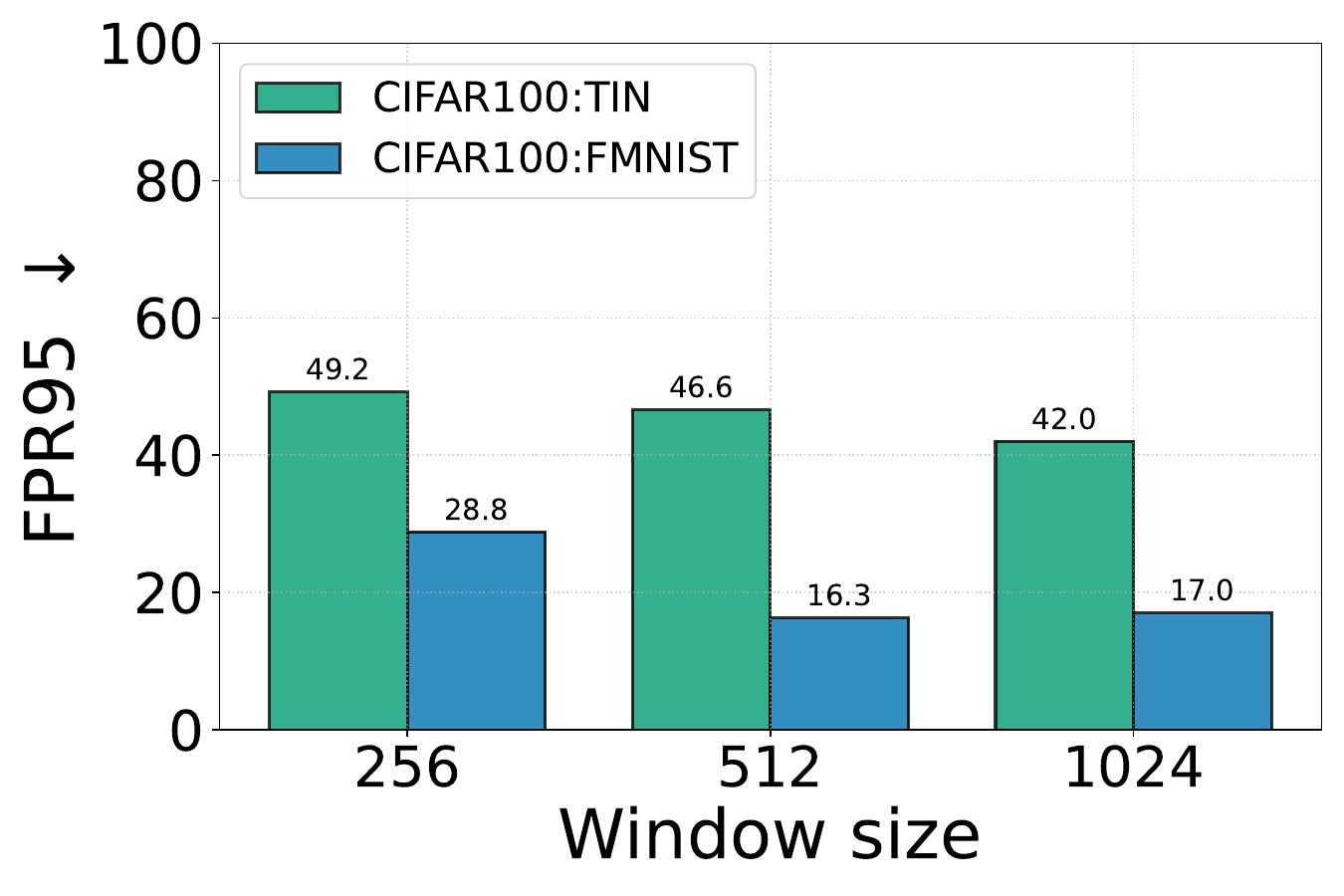}
    \caption{\textbf{Effect of window size.} We show results with CIFAR100 as the ID and both ID/OOD datasets unseen during training of \method.
    A larger context window leads to better performance.
    }
    \label{fig:window_size}
\end{figure}

\textbf{Window size.}
We show the effect of the window size in \cref{fig:window_size}, which shows that a larger context is on average beneficial.

\begin{figure}
    \centering
    \includegraphics[width=0.95\linewidth]{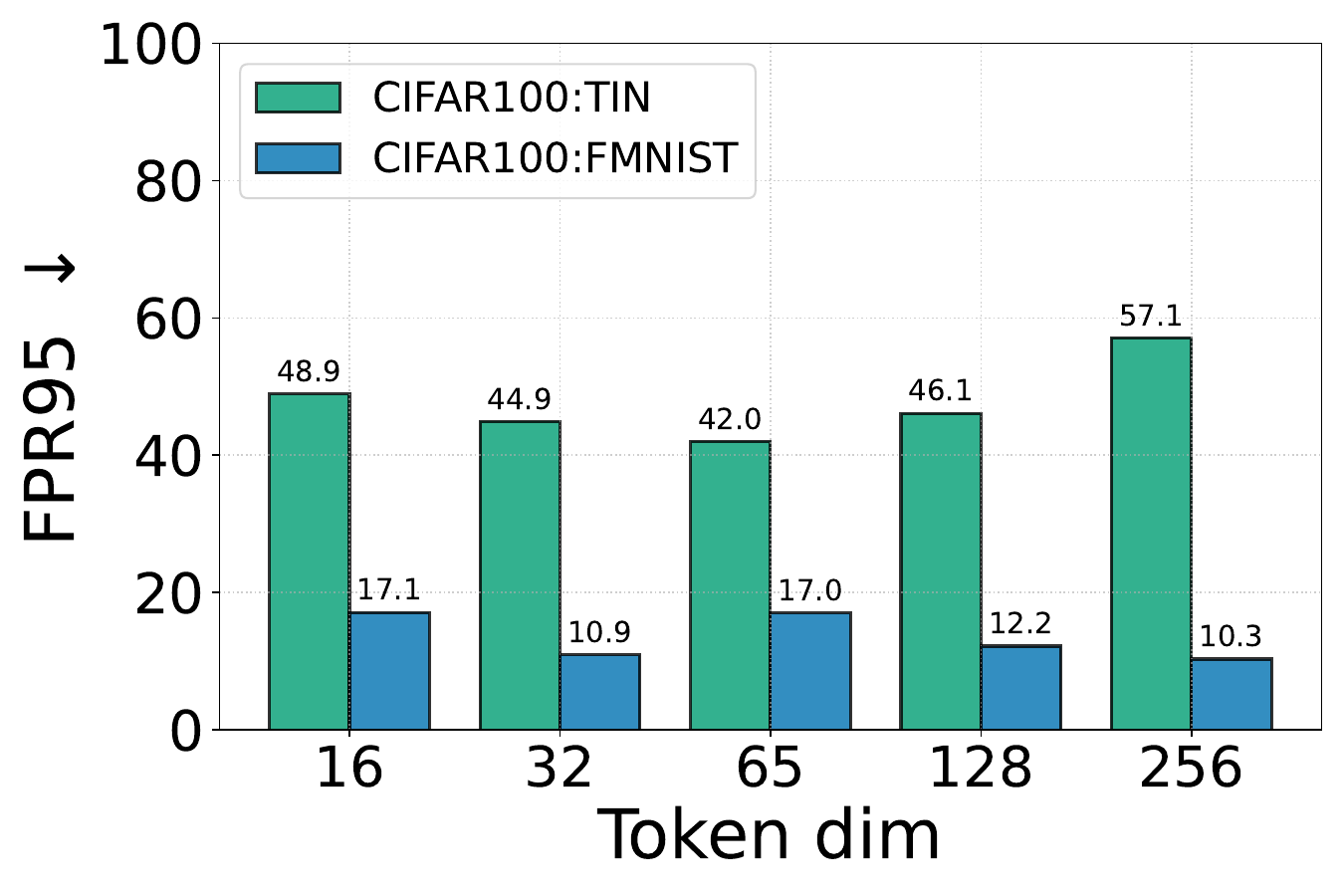}
    \caption{\textbf{Effect of token size.} We show results with CIFAR100 as the ID and both ID/OOD datasets unseen during training of \method. We use a dimensionality of 65.}
    \label{fig:token_size}
\end{figure}

\textbf{Token size.}
We show the effect of the token size in \cref{fig:token_size}, which shows that a token dimensionality between 32 and 128 leads to good average performance. We use a dimensionality of 65.

\begin{table}[t]
\begin{center}
\caption{\textbf{Evaluating with equidistant vs. random positions.} We show the average results for 5 checkpoints over three seeds with CIFAR100 as the ID and both ID/OOD datasets unseen during training of \method.
}
  \begin{tabular}{c|cc}
    \toprule
       & \textbf{TIN} & \textbf{FMNIST} \\
    \cline{2-2} \cline{3-3}
       & FPR ($\downarrow$) & FPR ($\downarrow$)\\
    \midrule
    Random & 50.7 & 26.2\\
\rowcolor{orange!30!white} Equidistant & \textbf{42.0} & \textbf{17.0}\\
   \hline
\end{tabular}
\label{tab:equi_vs_random}
\end{center}
\end{table}

\textbf{Equidistant vs. random window positions.}
We compare the equidistant windowing-based evaluation to randomly selecting the positions for $p$ in \cref{tab:equi_vs_random}, which shows that the equidistant sampling leads to better results than random.

\begin{table}[t]
\begin{center}
\caption{\textbf{Comparing contiguous windows against windows of activations from random locations.} We show results with CIFAR100 as the ID and both ID/OOD datasets unseen during training of \method.
}
  \begin{tabular}{c|cc}
    \toprule
       & \textbf{TIN} & \textbf{FMNIST} \\
    \cline{2-2} \cline{3-3}
       & FPR ($\downarrow$) & FPR ($\downarrow$)\\
    \midrule
    Random & 47.3 & 20.1\\
\rowcolor{orange!30!white} Contiguous & \textbf{42.0} & \textbf{17.0}\\
   \hline
\end{tabular}
\label{tab:cont_vs_random}
\end{center}
\end{table}

\textbf{Contiguous vs. random activations.}
We compare training on windows of neighboring rows against windows consisting of random rows in \cref{tab:cont_vs_random}, which shows that using activation windows outperforms combining tokens from random locations in the full activation traces.

\section{Computational cost}

On a machine with a single NVIDIA GeForce RTX 3090, \method processes samples for the CIFAR100:FMNIST experiment at 17.7 milliseconds per image. This includes 4.1 ms for inference of the classifiers while saving activations, and 13.6 ms for the subsequent scoring. 
While this is generally slower than heuristic baselines, we did not make attempts to improve inference time in this work. For example, we save the full activation traces, rather than skipping the first $100k\%$. Therefore, the cost can be reduced significantly by saving only the activations after $100k\%$, lowering $p$, using techniques such as distillation, etc.


\end{document}